\documentclass{article}

\PassOptionsToPackage{numbers, compress}{natbib}    

 \usepackage[eandd, final]{neurips_2026}

\usepackage[utf8]{inputenc} 
\usepackage[T1]{fontenc}    
\usepackage{hyperref}       
\usepackage{url}            
\usepackage{booktabs}       
\usepackage{amsfonts}       
\usepackage{nicefrac}       
\usepackage{microtype}      
\usepackage{xcolor}         

\usepackage{graphicx}
\usepackage{tabularx}
\usepackage[table]{xcolor}
\usepackage{colortbl}
\usepackage{makecell}
\usepackage{amsmath, amssymb}
\usepackage{multirow}
\usepackage{subcaption}

\title{NavOCR: A Dataset Generator for Navigation-Relevant Text Detection in Mobile Robots}

\author{%
  \normalfont
  \begin{tabular}{@{}cccc@{}}
    \textbf{Chaehyeuk Lee}\textsuperscript{*} &
    \textbf{Sehyeon Yoon}\textsuperscript{*} &
    \textbf{Sooyong Shin}\textsuperscript{*,$\ddagger$} &
    \textbf{Youngsun Je}\textsuperscript{*,$\ddagger$}
  \end{tabular}
  \\[0.3em]
  \begin{tabular}{@{}ccccc@{}}
    \textbf{Jinmyoung Lee} &
    \textbf{Seula Lee} &
    \textbf{Tu Vo} &
    \textbf{Sheir A. Zaheer} &
    \textbf{Chan Y.~Park}\textsuperscript{$\dagger$}
  \end{tabular}
  \\[0.8em]
  KC Machine Learning Lab\\
  Seoul 06181, Republic of Korea\\
  \texttt{chan.y.park@kc-ml2.com}
}

\begin{document}

\maketitle

{%
  \renewcommand{\thefootnote}{\fnsymbol{footnote}}
  \footnotetext[1]{Equal Contribution.}
  \footnotetext[2]{Corresponding Author.}
  \footnotetext[3]{Work done during internships at KC ML2 through the KAIST EE Co-op program.}
}

\begin{abstract}

Textual cues provide important navigation-relevant semantic information like room names, store signs, and floor labels.
However, conventional optical character recognition (OCR) systems and datasets are designed to detect all visible text, including advertisements and price tags, regardless of their relevance to navigation tasks.
This characteristic of OCR can produce noisy semantic cues, making it difficult to identify which text is useful for robot navigation.
A straightforward solution is to curate existing OCR datasets by retaining only navigation-relevant text and removing irrelevant annotations, but this process requires substantial manual effort.
To address this problem, we introduce NavOCR, a dataset generator for navigation-relevant text detection that does not require manual curation.
By leveraging conventional OCR, open map resources, and filtering with a vision-language embedding model, NavOCR identifies which text instances serve as place identifiers for robot navigation and constructs datasets from images available on the web.
NavOCR aims to complete the entire process within a single day, from data collection to model training, enabling rapid adaptation to diverse environments and languages.
Compact models trained on datasets generated by NavOCR achieve higher detection accuracy and substantially better computational efficiency than large language models and open vocabulary detectors.
We further show that detecting navigation-relevant text improves the quality of semantic cues used for localization and mapping in robot navigation applications.
Our code is available at \url{https://github.com/kc-ml2/NavOCR}.

\end{abstract}

\section{Introduction}
\label{sections/introduction}

\begin{figure}[t]
    \centering
    \includegraphics[width=0.80\linewidth]{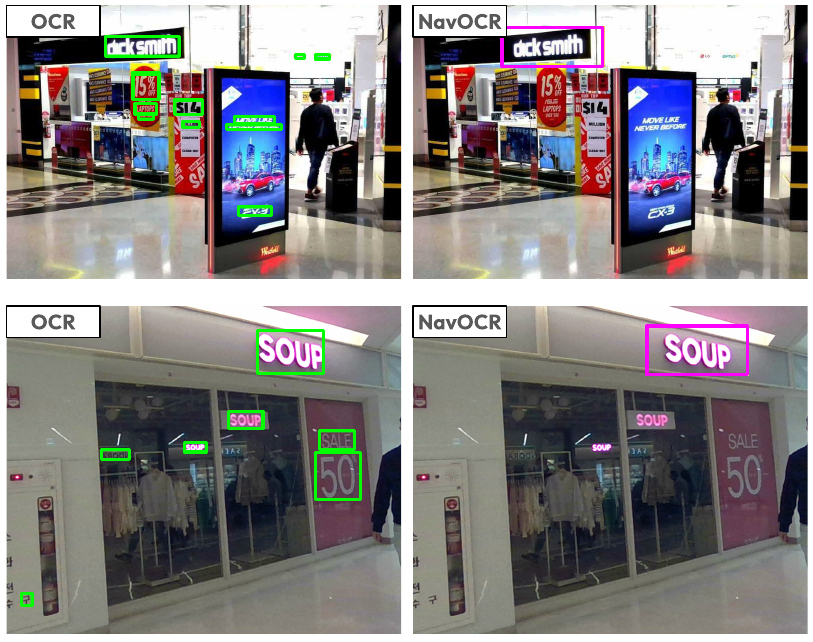}
    \caption{Example of result from OCR vs. NavOCR. While OCR detects all visible text including irrelevant ones (e.g., price tags, advertisements), the model trained with NavOCR selectively detects only navigation-relevant text, such as store signboards, floor labels, and room names.}
    \label{fig:overview}
\end{figure}

Text is important for navigation.
Humans routinely rely on textual cues such as room names, directional signs, store names, and floor labels to make navigational decisions.
Such navigation-relevant text serves as a place identifier that complements visual perception, enabling efficient place recognition and wayfinding.

The same principle applies to robotic systems.
Leveraging textual information can help mobile robots deployed in delivery and logistics environments achieve more robust navigation and support additional functionality.
Recent work has explored the use of textual information for robot navigation \citep{chen2025signage, chandaka2025humanlikenavigationworldbuilt, agrawal2025arxiv}.
However, using text in robotic systems remains challenging.

A major difficulty is that not all visible text is useful for navigation, and some text can even introduce noise.
Conventional optical character recognition (OCR) systems and datasets are designed to detect all visible text \citep{ppocr}, without distinguishing whether each text instance provides information for navigation.
Commercial environments often contain advertisements, price tags, and decorative text, alongside navigation-relevant text.
As a result, OCR outputs can produce noisy semantic cues for robot navigation.
For example, when a robot observes both a price tag and a store name, OCR alone cannot identify which text should be used for place recognition.
Such noise can be filtered when a predefined database of place names is available \citep{text7, text8}, but this prior knowledge is often unavailable in unknown environments where a robot must perform simultaneous localization and mapping (SLAM).

A straightforward solution is to curate existing OCR datasets by retaining only navigation-relevant text and removing irrelevant annotations, but this process requires substantial manual effort.
Moreover, publicly available datasets with related objectives are often limited to specific regions, environments, or languages \citep{sign3, sign5, tang2023streetviewshopsigns, do2024signboardtext}.

To address this challenge, we introduce NavOCR, a dataset generator for navigation-relevant text detection.
NavOCR constructs training and evaluation datasets without requiring additional manual curation.
This automated dataset generation is enabled by combining conventional OCR \citep{ppocr}, open map resources \citep{OpenStreetMap}, and CLIP-based \citep{clip} filtering.
Our results show that compact models trained on datasets generated by NavOCR achieve higher accuracy and substantially better efficiency than large language models (LLMs) \citep{qwen3.5} and open-vocabulary detectors \citep{liu2023grounding, Cheng2024YOLOWorld}.
These LLMs and open-vocabulary detectors represent two rapidly advancing classes of general purpose models.
We further evaluate the trained models in downstream navigation applications and show that detecting navigation-relevant text improves the quality of semantic cues used for localization and mapping.

To support practical use across diverse environments and languages, NavOCR aims to complete the entire process within a single day, from data collection to model training, and incorporates a license screening step during image collection to mitigate licensing risks.

Our contributions are summarized as follows:

\begin{itemize}
    \item We define navigation-relevant text detection as the task of localizing text that identifies or represents places for robot navigation.
    \item We propose NavOCR, a dataset generator that produces training and evaluation data from publicly available images and open map resources.
    \item We demonstrate that compact models trained with NavOCR improve both detection accuracy and downstream navigation performance while requiring substantially less computation than general purpose alternatives.
\end{itemize}

\section{Related Work}
\label{sections/related_work}

Scene text detection is an important problem in computer vision because textual cues provide rich semantic information for scene understanding and visual reasoning \citep{text_survey, text_spotting}.
Prior works have shown that detecting text in natural scenes remains challenging due to variations in scale, orientation , illumination, and shapes \cite{mask_spotter, fourier, east}. 
In robotics, robust text detection and recognition, often using optical character recognition (OCR) \citep{ppocr}, is especially important for navigation, localization, and human–robot interaction, where robots must interpret signs, labels, and environmental instructions in real time \citep{text5}.
Rather than covering the broader literature on text detection and OCR, we focus on studies that address signboard detection or leverage text detection for robotic applications.

\subsection{Signboard Detection}
Since navigation-relevant text often appears on storefronts or signboards, our problem is closely related to signboard detection.
Early datasets such as Street View Text (SVT) \citep{wang2010word} used Google Street View images and nearby business names as lexical cues for outdoor word spotting, but contained only a few hundred images and still relied on manual annotation.
\citet{sign1} constructed a shop signboard dataset from Google Street View images, while \citet{sign5} further proposed OSO-YOLOv5 for extracting store signboards from street view images.
More recent resources, such as the Streetscape Shop Sign Recognition Competition \citep{tang2023streetviewshopsigns}, SignboardText \citep{do2024signboardtext}, and Street View Signboard Objects (SVSO) \citep{sign3}, provide task focused benchmarks for signboard text recognition.
Although these resources are closely related in terms of visual domain, they are conventional annotated datasets rather than methods for automated dataset generation.
Even when external or automatic components are used, they typically assist lexicon construction \citep{wang2010word} or annotation post processing \citep{tang2023streetviewshopsigns}, rather than eliminating manual curation for dataset construction. 

In contrast, our work introduces a dataset generation pipeline that produces training labels for navigation-relevant text without manual annotation or manual curation.
Since the pipeline can be repeatedly applied to new target regions, it supports both region specific data construction and broader deployment.

\subsection{Text in Robot Applications}

Early studies on text-based robot navigation, such as \citet{text1} and \citet{text2}, relied on strongly constrained text detection pipelines.
These approaches employed hand-crafted features and strong environmental priors, such as predefined character sets, wall-following exploration and fixed sign heights.
While effective in structured indoor settings, such assumptions limit their ability to generalization.
In contrast, our work targets text detection in cluttered real-world environments without relying on environment-specific priors, enabling broader generalization.

\citet{text3} proposed the first attempt to identify navigation-relevant text by retrieving nearby map information using an address-based query, and then restricting text detection to a predefined lexicon.
In contrast, our approach detects navigation-relevant text without relying on any prior database or lexicon, enabling deployment in previously unknown environments.
\citet{text8} exploit text spotting as a complementary cue for global localization when known textual identifiers are detected.
Similarly, \citet{text9} exploit parking slot numbers as uniquely identifiable textual labels to perform Monte-Carlo localization \citep{Prob_robot} in underground parking environments.
These approaches rely on predefined textual identifiers or domain-specific vocabularies and treat text as an auxiliary cue for pose estimation rather than as an object to be mapped.
Similar assumptions are also made in \citet{text6, sign2, sign4}.
Recent work by \citet{chen2025signage} shares the same limitation, as it relies on a predefined database.

More recently, \citet{chandaka2025humanlikenavigationworldbuilt, agrawal2025arxiv} have utilized open-vocabulary detectors \citep{liu2023grounding, owlvit} and vision-language models \citep{bai2025qwen25vltechnicalreport} to address challenges related to cluttered text instances in real-world environments.
While these approaches share a similar motivation, they typically require large-scale models or network connectivity, limiting their applicability to real-world robotic systems.

In summary, prior research on text detection for robotics often relies on predefined lexicons, external databases, or heavy models.
In contrast, our work focuses on detecting navigation-relevant text without relying on any prior database or lexicon, while remaining computationally lightweight.

\section{Dataset Generator}
\label{sections/dataset}

\begin{figure}[b]
    \centering
    \includegraphics[width=1.0\linewidth]{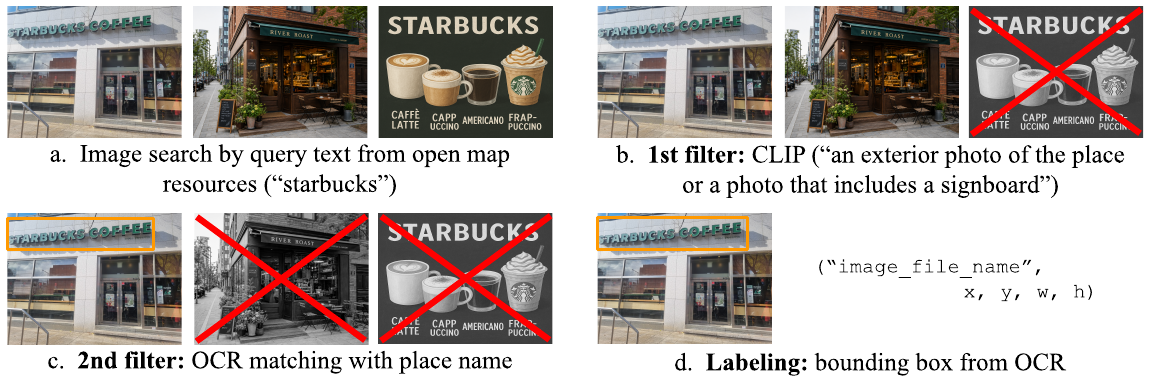}
    \caption{Dataset generation pipeline of NavOCR. Images are collected by query text from open map resources. CLIP-based filter identifies the data with natural-language prompt. Then, OCR filter selects data according to text similarity. The final label is a bounding box from OCR.}
    \label{fig:dataset}
\end{figure}

NavOCR is designed to generate datasets for selectively detecting navigation-relevant text in robot navigation while suppressing irrelevant textual elements.
We define \emph{navigation-relevant text} as textual elements that can serve as landmarks or place identifiers for place recognition.
Fig.~\ref{fig:overview} shows example outputs of navigation-relevant text detection.
In this section, we describe the automatic dataset generation pipeline in detail.
The brief dataset generator pipeline is also described in Fig.~\ref{fig:dataset}.

\subsection{Dataset Generation Pipeline}
\label{subsec/dataset}

\noindent\textbf{Assumption} \; The construction of the dataset was based on the following assumption: Text corresponding to the place name is likely to appear in photographs taken at those locations.
Since such text typically matches the official name of the place, it can serve as a representative descriptor of that location, i.e., a place identifier.
Therefore, text in an image that is identical or highly similar to the place name can be regarded as \textit{navigation-relevant text}.

\noindent\textbf{a) Query text extraction from open map resources} \; 
NavOCR first retrieves places from open map resources such as OpenStreetMap \citep{OpenStreetMap} using category keywords such as \textit{hospital}, \textit{bakery}, \textit{shop}, \textit{store}, and \textit{restaurant}.
The search can be restricted to a target region through the map settings.
The name of each retrieved place is then added to a query text list for image search.

\noindent\textbf{b) Image collection using a query text list} \;
For each name in the query text list, NavOCR searches for associated photographic images using multiple search engines.
To mitigate licensing risks, license filters provided by search engines can be used to prioritize images that are available for research use.
NavOCR randomly samples a predefined number of images from the search results.
In our experiments, we collect 20 images per name query.
At this stage, no filtering is applied based on image content, and the corresponding place name is stored with each collected image.

\noindent\textbf{c) First filtering: CLIP-based filtering} \;
Despite query-based image collection, irrelevant images can still be collected, such as those showing products in stores or restaurant menu boards.
To remove such cases, NavOCR applies CLIP-based filtering \citep{clip}.
Although CLIP has more limited capabilities than recent VLMs, it is well suited for filtering tasks and offers high computational efficiency.
We use the text prompt ``an exterior photo of the place or a photo that includes a signboard'' as the CLIP label.
NavOCR then computes the CLIP score of each collected image.
Images with a CLIP score below 0.7 are excluded.
The CLIP score threshold is selected heuristically.
This filtering step increases the proportion of exterior place photos in the collected image set.

\noindent\textbf{d) Second filtering: Text based filtering} \;
Conventional OCR \citep{ppocrv5} is applied to the filtered images to extract text from the scenes.
The similarity between each OCR-detected text string and the corresponding place name stored in step b is calculated using the normalized Levenshtein distance \citep{text7, text_distance}.
Only images containing at least one text string with a similarity score of 0.5 or higher are retained, and the remaining images are discarded.
The threshold is determined empirically.
Through this step, NavOCR retains only images that contain navigation-relevant text.

\noindent\textbf{e) Label generation} \;
From the images that passed both filtering stages, bounding boxes of text segments extracted via OCR exhibiting a high similarity to the corresponding place name were selected as labels.
Each data sample in the dataset was stored in the following format:
("image file name", $(x_1,y_1,w_1,h_1), \ldots, (x_n,y_n,w_n,h_n)$),
where $(x, y, w, h)$ denotes the bounding box coordinates.

\subsection{Pipeline Runtime}
Our dataset generation pipeline is computationally efficient.
CLIP \citep{clip} can process hundreds of images per second on consumer-grade GPUs such as the NVIDIA RTX 4090, while PaddleOCR \citep{ppocrv5} can process tens of images per second.
In our experiments, data collection took approximately 10 hours, followed by 6 hours for filtering and another 6 hours for model training.
Thus, the entire process, from data collection to model training, can be completed within a single day.


\section{Evaluation}
\label{sections/benchmark}

In this section, we evaluate the quality of the dataset generated by NavOCR through both direct and indirect evaluations.
For direct evaluation, we compare the outputs of our dataset generator with human annotations, including text transcriptions, on a set of 304 images.
For indirect evaluation, we compare navigation-relevant text detection models trained on datasets generated by different methods. We evaluate their performance on a manually annotated test set of 1,554 images to assess the effectiveness of each dataset.
Additionally, we compare the inference speed of these methods to demonstrate the effectiveness of task-specific datasets for closed-set detection in robotic applications.

\subsection{\textbf{Preparation of Test Set}}

\begin{figure}[b]
    \centering
    \includegraphics[width=1.0\linewidth]{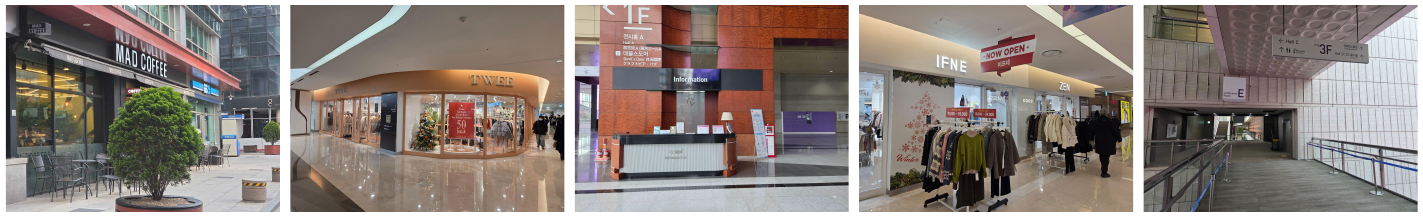}
    \caption{Test set for evaluating navigation-relevant text detection. The dataset covers shopping malls, a convention center, and outdoor commercial streets, and includes three categories of navigation-relevant text: signboards, room names, and floor labels. All manually annotated.}
    \label{fig:benchmark}
\end{figure}

For this evaluation, we constructed a manually-annotated, independent test set comprising 1,554 images with bounding box annotations and 304 images with text-transcription annotations, as illustrated in Fig.~\ref{fig:benchmark}.
To avoid geographical overlap, we explicitly excluded test set locations when collecting training images.
To prevent geographical overlap, we explicitly excluded the test set locations during the image collection stage for the training dataset.
Moreover, all test images were manually annotated to prevent evaluation bias that could favor NavOCR or LLM if the test set were generated using methods overlapping with its pipeline.
The test set was collected from eight distinct locations covering three types of environments: shopping malls, a convention center, and outdoor commercial streets.
It contains three types of navigation-relevant text: signboards, room names, and floor labels.
The test set is available at \url{https://huggingface.co/datasets/ML2/navocr-testsets}.
To ensure consistency of the test set, we define the following annotation guidelines.
These guidelines were not applied during the training dataset generation.

\begin{itemize}
    \item For a single place, only one text instance that best represents the location is annotated.
    \item If multiple places are visible in a single image, text for each place is annotated separately.
    \item Text located beyond an approximate distance of 20 meters is not annotated.
    \item Text is not annotated if the angle between the surface normal of the text-bearing surface and the camera's viewing direction exceeds 50 degrees.
\end{itemize}

\subsection{\textbf{Dataset Quality}}
\label{subsec/quality}

Table~\ref{tab:dataset_quality} compares text selections made by different dataset generators against human-selected text, which serves as the ground truth (GT).
We use a test set of 304 manually captured images, each annotated with a list of navigation-relevant text instances.
The ``NavOCR generator'' refers to our proposed dataset generation method described in Section \ref{sections/dataset}.
``Unfiltered OCR'' refers to the raw PP-OCRv5 \citep{ppocrv5} output without additional filtering.
For ``LLM generator'', we first extracts all text instances using PP-OCRv5 from an image.
A Qwen3.5-based \citep{qwen3.5} reranker then uses a prompt to select and output text strings that are navigation-relevant and representative of the location.

We calculate the F1-score by comparing the selected text instances with the manually annotated text instances.
Before matching, text strings are normalized by removing whitespace and special characters and applying case-insensitive comparison.
Predicted and ground-truth text instances are matched using normalized Levenshtein similarity \citep{text_distance} with a threshold of 0.7.
We compute precision, recall, and micro-averaged F1-score \citep{brownlee2020imbalanced} using greedy one-to-one text matching.

The NavOCR generator achieves higher agreement with human annotations than all LLM generators.
All LLM generator configurations outperform unfiltered OCR, confirming that the LLM performs meaningful filtering.
However, their performance remains below that of NavOCR.
The 35B model generally outperforms the 9B model, although the difference between their best configurations is small. 
Rsesults for all prompts are provided in Appendix~\ref{append:dataset_quality_prompts}.

\begin{table}[!htbp]
\centering
\caption{Comparison of text selections made by different dataset generators against human-selected text as ground truth (GT) on 304 images. The best-performing configuration among six prompts is reported for each LLM-based generator. The NavOCR generator achieves the highest F1-score, substantially outperforming LLM generators.}
\label{tab:dataset_quality}
\begin{tabular}{lccc}
\toprule
Method & F1-score & Precision & Recall \\
\midrule
\textbf{NavOCR generator (Ours)} & \textbf{0.696} & \textbf{0.574} & 0.886 \\
Unfiltered OCR \citep{ppocrv5} & 0.191 & 0.107 & \textbf{0.895} \\
LLM generator (Qwen3.5-9B) \citep{qwen3.5} & 0.420 & 0.289 & 0.772 \\
LLM generator (Qwen3.5-35B-A3B) \citep{qwen3.5} & 0.426 & 0.301 & 0.729 \\
\bottomrule
\end{tabular}
\end{table}

\subsection{\textbf{Text Detection Performance}}

To evaluate the effectiveness of the generated datasets, we fine-tune the same model architectures on two datasets: one generated by NavOCR and the other using an LLM-based pipeline.
As described in Sec.~\ref{subsec/quality}, the LLM-based pipeline extracts text and bounding boxes using PP-OCRv5 \citep{ppocrv5}, then filters them using a Qwen3.5-based~\citep{qwen3.5} reranker.
For the LLM-based baseline, we test six different prompts as in Section \ref{subsec/quality} and report the best-performing configuration in this experiment.

Both training datasets contain the same 15,000 images, differing only in how their annotations were generated: using NavOCR or an LLM-based pipeline.
The generation process is fully automated without manual curation or cherry-picking.
The process is fully automated without manual curation.
Approximately 6\% of the images are either unrelated to the queried place or contain no navigation-relevant text, but are retained during training.

Table~\ref{tab:detection_performance} reports the detection performance of models trained on each dataset, evaluated on an independent test set of 1,554 images with manually annotated bounding boxes.
We fine-tune PP-YOLOE-s \citep{ppyoloe}, RT-DETRv2-s \citep{rtdet}, and PP-OCRv5 \citep{ppocrv5} text detection module (mobile\_det) from their respective pretrained weights.
Training details are provided in Appendix~\ref{append:training_hyperparameters}.

Models trained on the NavOCR-generated dataset achieve higher AP@0.25 across all three architectures, with average gains of 0.120 in AP@0.25 and 0.129 in AP@0.50.
In contrast, LLM-trained models gain an average of 0.072 in AP@0.75, possibly due to the LLM generator's tendency to split text into shorter, word-level instances with tighter bounding boxes.
NavOCR's gains at lower IoU thresholds are numerically larger than the LLM's advantage at AP@0.75.
For our target application, identifying navigation-relevant text is the primary objective, while moderate bounding-box localization errors are tolerable.
Therefore, we place greater emphasis on AP at lower IoU thresholds, which reduces the influence of precise box alignment when evaluating detection performance.


\begin{figure}[t]
    \centering
    \includegraphics[width=\linewidth]{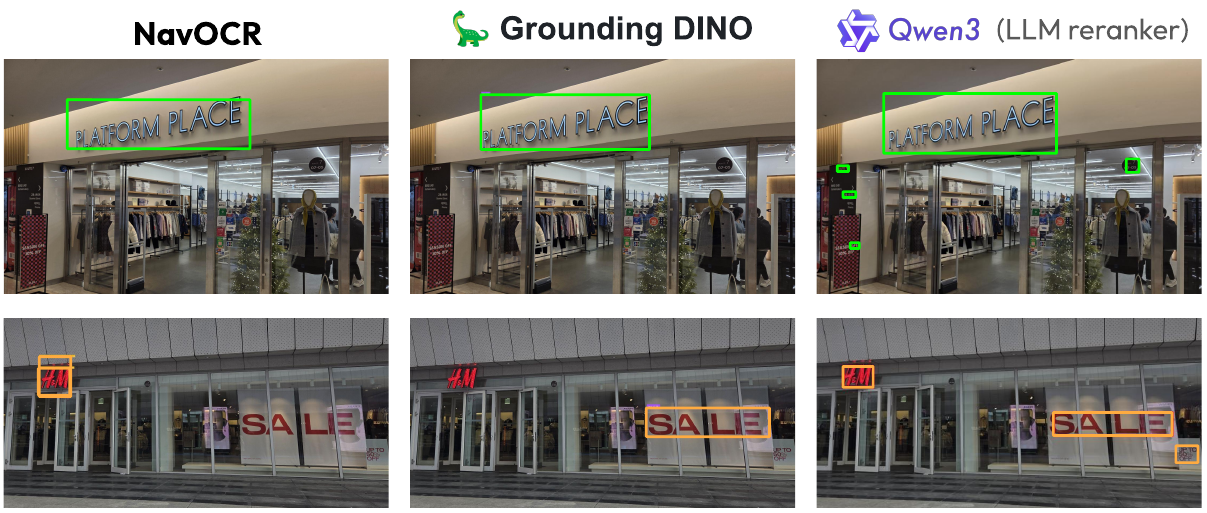}
    \caption{Examples of navigation-relevant text detection results. A text detection model trained with NavOCR focuses on navigation-relevant text, whereas Grounding DINO and LLM reranker (Qwen3.5-9B) detect a broader set of text instances like advertisements or fail to consistently identify navigation-relevant text.}
    \label{fig:ocr_comparison}
\end{figure}

\begin{table}[t]
\centering
\caption{Navigation-relevant text detection performance of models fine-tuned on datasets generated by NavOCR and an LLM-based pipeline. Both datasets contain the same 15,000 training images, differing only in their annotations. Evaluation is conducted on 1,554 manually annotated test images. NavOCR-trained models achieve higher AP@0.25 across all architectures and higher average AP@0.50, while LLM-trained models achieve higher average AP@0.75.}
\label{tab:detection_performance}
\begin{tabular}{lccc}
\toprule
Method & AP@0.25 & AP@0.50 & AP@0.75 \\
\midrule
PP-YOLOE \citep{ppyoloe} (NavOCR) & \textbf{0.827} & \textbf{0.711} & 0.147 \\
PP-YOLOE \citep{ppyoloe} (LLM) & 0.693 & 0.622 & \textbf{0.349} \\
\midrule
RT-DETRv2 \citep{rtdet} (NavOCR) & \textbf{0.787} & \textbf{0.676} & \textbf{0.153} \\
RT-DETRv2 \citep{rtdet} (LLM) & 0.624 & 0.356 & 0.068 \\
\midrule
PP-OCRv5 mobile\_det \citep{ppocrv5} (NavOCR) & \textbf{0.594} & 0.423 & 0.064 \\
PP-OCRv5 mobile\_det \citep{ppocrv5} (LLM) & 0.530 & \textbf{0.444} & \textbf{0.162} \\
\bottomrule
\end{tabular}
\end{table}

\subsection{\textbf{Inference Speed}}

We evaluate the inference speed of models trained on the NavOCR-generated dataset.
We compare the models with general-purpose baselines, including two open-vocabulary detectors, GroundingDINO \citep{liu2023grounding} and YOLO-World \citep{Cheng2024YOLOWorld}, and Qwen3.5-based~\citep{qwen3.5} rerankers that perform the filtering process of our dataset generator at inference time.
Evaluating inference speed is important, as our work targets resource-constrained robotic platforms.
Especially, our target application is text mapping, which typically requires approximately 10-15 fps for the entire pipeline.
The prompts for the open-vocabulary detectors and Qwen3.5-based~\citep{qwen3.5} rerankers are provided in the caption of Table~\ref{tab:inference_speed} and Appendix~\ref{append:llm_prompt}, respectively.
All prompt results are provided in Appendix~\ref{append:inference_speed_prompt}.
All evaluations are conducted on a system equipped with an Intel Core i7-13700K CPU, 64~GB of RAM, and a single NVIDIA RTX~4090 GPU.

Table \ref{tab:inference_speed} reports the AP and inference speed of the evaluated models. 
Both open-vocabulary detectors and Qwen3.5-based~\citep{qwen3.5} rerankers show limitations in detection performance and inference speed, with all Qwen3.5-based~\citep{qwen3.5} configurations operating below 10 FPS.
Among the open-vocabulary detectors, GroundingDINO \citep{liu2023grounding} achieves the highest AP but shows substantial sensitivity to prompt wording.
Even semantically similar prompts can lead to large performance differences.
YOLO-World \citep{Cheng2024YOLOWorld} achieves considerably lower AP on navigation-relevant text.
In contrast, NavOCR models achieve higher detection performance while maintaining faster inference, demonstrating the effectiveness and efficiency of task-specific detectors for real-time robotic applications.

\begin{table}[t]
\centering
\caption{Inference speed \& detection results for navigation-relevant text detection on an independent manually annotated dataset. The model trained with NavOCR achieves the best performance in terms of both accuracy and efficiency. For each LLM size, we tested six different prompts and selected the best-performing one. (GroundingDINO prompt A: ``signboard. shop sign. storefront sign. signboard text. floor label. shop sign text.'' GroundingDINO prompt B: ``signboard. shop sign. storefront sign. floor label. text in signboard. text in shop sign.''}
\label{tab:inference_speed}
\begin{tabular}{lccc}
\toprule
Method & AP@0.25 & AP@0.50 & FPS \\
\midrule
\textbf{PP-YOLOE \citep{ppyoloe} (NavOCR)} & \textbf{0.827} & \textbf{0.711} & 111.1 \\
RT-DETRv2 \citep{rtdet} (NavOCR) & 0.787 & 0.676 & \textbf{142.9} \\
PP-OCRv5 \citep{ppocrv5} (NavOCR) & 0.594 & 0.423 & 68.0 \\
\midrule
PP-OCRv5 \citep{ppocrv5} + LLM reranker (Qwen3.5-0.8B \citep{qwen3.5}) & 0.199 & 0.162 & 8.4 \\
PP-OCRv5 \citep{ppocrv5} + LLM reranker (Qwen3.5-2B \citep{qwen3.5}) & 0.224 & 0.183 & 8.1 \\
PP-OCRv5 \citep{ppocrv5} + LLM reranker (Qwen3.5-4B \citep{qwen3.5}) & 0.226 & 0.183 & 5.3 \\
PP-OCRv5 \citep{ppocrv5} + LLM reranker (Qwen3.5-9B \citep{qwen3.5}) & 0.266 & 0.220 & 5.2 \\
\midrule
GroundingDINO-base (prompt A) \citep{liu2023grounding} & 0.592 & 0.546 & 12.3 \\
GroundingDINO-base (prompt B) \citep{liu2023grounding} & 0.388 & 0.343 & 11.6 \\
GroundingDINO-tiny (prompt A) \citep{liu2023grounding} & 0.520 & 0.449 & 17.2 \\
GroundingDINO-tiny (prompt B) \citep{liu2023grounding} & 0.446 & 0.375 & 15.6 \\
YOLO-World \citep{Cheng2024YOLOWorld} & 0.071 & 0.054 & 19.6 \\
\bottomrule
\end{tabular}
\end{table}

\section{Applications}
\label{sections/applications}

Navigation-relevant text detection models trained with NavOCR can replace conventional OCR and improve performance of robot navigation tasks.
In this section, we examine the effect of applying navigation-relevant text detection on two downstream applications: localization on visitor maps and text instance mapping.
The experiments in this section are designed to evaluate the impact of NavOCR in downstream applications, rather than to provide comprehensive comparisons with state-of-the-art methods for each task.

\subsection{Application 1: Localization on Visitor Maps}
\label{app:1}

\begin{figure}[b]
    \centering
    \includegraphics[width=1.0\linewidth]{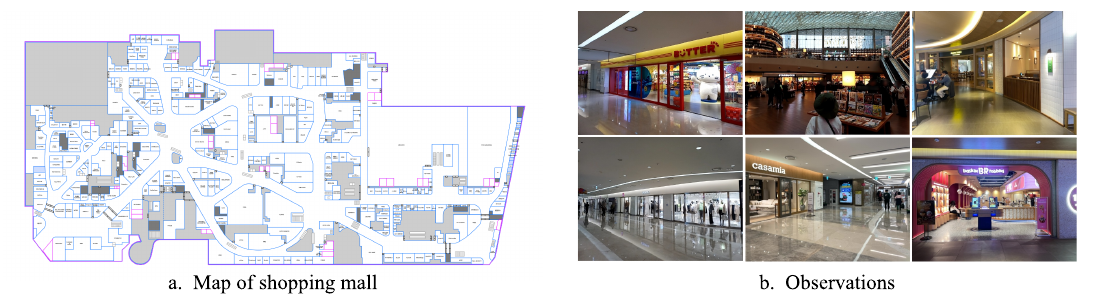}
    \caption{Real-world environment for testing the applications (localization on visitor maps, text instance mapping) of navigation-relevant text detection: a large-scale indoor shopping mall containing a variety of textual elements (e.g., signboards, advertisements).}
    \label{fig:environment}
\end{figure}

\citet{text7} proposed an online map-based localization using OCR, which serves as a foundational work for recent robotics studies that leverage textual information.
To evaluate the effect of the training dataset independently of the model architecture, we replace the OCR module (PP-OCRv5 \citep{ppocrv5}) with a model of the same architecture fine-tuned on the NavOCR-generated dataset.
For online maps, we replace it with visitor maps.

We follow the same approach proposed by \citet{text7}.
Text strings are extracted from the input image using OCR.
The similarity between each extracted text string and the text entries in the visitor map is computed using the Levenshtein distance \citep{text_distance}.
Text entries in the map with high similarity scores are selected as anchors, and the location on the map is estimated by modeling each anchor as a Gaussian distribution.

Experiments were conducted using an actual visitor map in the real-world shopping mall as in Fig. \ref{fig:environment} and over 100 images manually taken on-site.
The environment covers an area of approximately 300 m × 640 m and contains 263 stores with English-language signboards.
The space was discretized into grid cells and localization accuracy was evaluated in terms of recall.

The results in Table \ref{tab:recall_vpr} show that the text detection model trained with NavOCR achieves higher recall.
Even when using vanilla OCR, many irrelevant text instances are filtered out through Levenshtein distance–based prioritization.
However, irrelevant text such as advertisements that share identical strings with store names in the visitor map cannot be fully eliminated, which may degrade the performance in vanilla OCR case.
In contrast, the text detection model trained with NavOCR suppresses such text instances that are not relevant to navigation at an earlier stage, thereby reducing data association ambiguity when matching textual anchors for robot localization.

\begin{table}[t]
\centering
\caption{Results of localization on visitor maps. We replace the vanilla OCR module used in a prior study~\citep{text7} with a navigation-relevant text detection model trained with NavOCR. The method with NavOCR achieves higher localization accuracy.}
\label{tab:recall_vpr}

\begin{tabular}{l c c}
\toprule
Method &
\makecell{Recall@1\\(20\,m $\times$ 20\,m grid)} &
\makecell{Recall@1\\(10\,m $\times$ 10\,m grid)} \\
\midrule
\citet{text7} + vanilla PP-OCRv5 \citep{ppocrv5} & 0.745 & 0.466 \\
\textbf{\citet{text7} + fine-tuned PP-OCRv5 (Ours)} & \textbf{0.813} & \textbf{0.576} \\
\bottomrule
\end{tabular}
\end{table}

\renewcommand{\arraystretch}{1.15}

\subsection{Application 2: Text Instance Mapping}
\label{app:2}

\begin{figure}[b]
    \centering
        \centering
        \includegraphics[width=\linewidth]{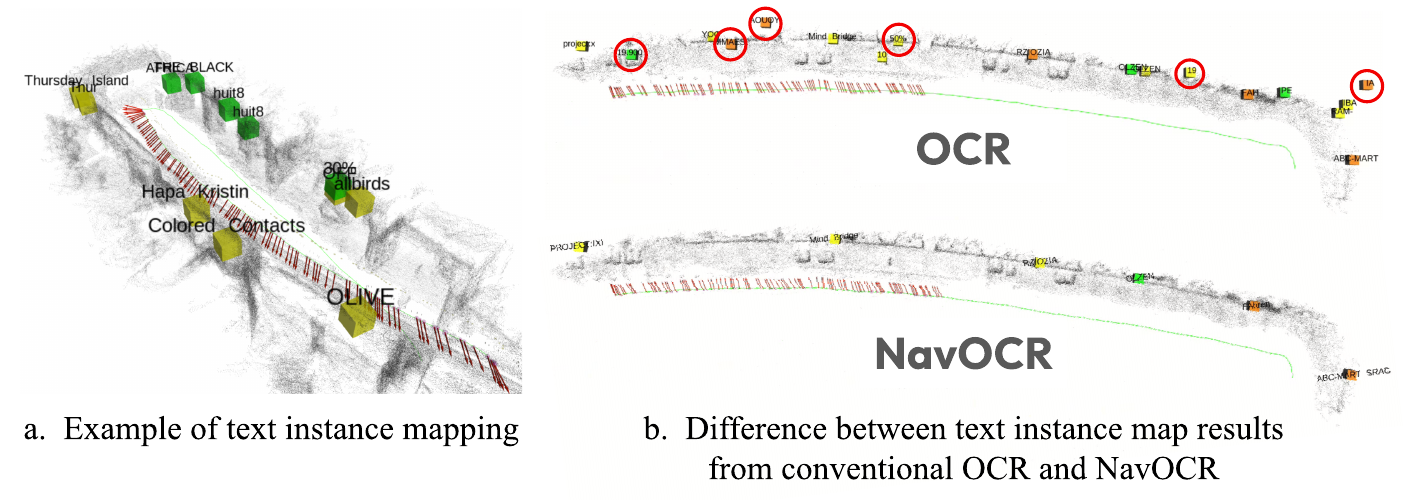}
        \caption{Examples of text instance mapping. The left image shows a real-world map generated by visual SLAM, with text instances overlaid on it. The two images on the right show results from another real-world environment using vanilla OCR and a text detection model trained with NavOCR, respectively. In the vanilla OCR case, the instances marked with red circles include advertisements, price tags, and reflected text, resulting in a map with more unnecessary information for human interpretation.}
        \label{fig:text_instance_mapping}
\end{figure}

TextSLAM \citep{text5} is a well-known method for mapping text instances into a SLAM map.
We replace its OCR module with the navigation-relevant text detection model trained with NavOCR.
We also implement a simplified version of TextSLAM by representing each OCR bounding box as a 3D point rather than a planar feature and omitting bundle adjustment.
This simplification is necessary because the original TextSLAM is computationally expensive and impractical for real robot deployment, running at only about 0.4 FPS in our experiments.
Finally, we replace the visual SLAM module in TextSLAM, changing it from ORB-SLAM2 \citep{orbslam2} to the more recent RTAB-Map \citep{Labb__2018}.

For text mapping evaluation, we selected the same large-scale indoor shopping mall as in Section \ref{app:1}.
The experiment was conducted over five trajectories, each 80-160 m long and containing 6-10 text instances, for a total of 640 m and 41 text instances.
The video sequences were captured using a stereo camera, Intel RealSense D455.
All methods were evaluated on the same hardware platform as in Section \ref{sections/benchmark}.
The video examples are available at \url{https://github.com/kc-ml2/TextMap_Examples}.

To evaluate computational cost, we measured the processing speed of each method in frames per second (FPS).
FPS was measured including text detection and mapping.
We adopted reprojection error \citep{multiview}, a metric used in Structure-from-Motion evaluations \citep{colmap}.
The reprojection error was computed on-the-fly for all frames as the pixel error of the reprojected center of each bounding box.
The reported values were averaged over 41 unique instances across five trajectories.

As shown in Table~\ref{tab:realworld_textmap}, TextSLAM using the text detection model trained with NavOCR consistently outperforms the vanilla OCR-based variant in terms of both reprojection error and FPS.
We attribute this improvement to the selective detection of navigation-relevant text, which reduces the number of detected text instances and improves their spatial separation.

Although the navigation-relevant text detection improves the quantitative mapping results, its practical benefit is more evident in the quality of the resulting text map.
In Fig. \ref{fig:text_instance_mapping}, a map constructed with vanilla OCR includes advertisements, price tags, and reflected text, which makes the map cluttered and difficult for humans to interpret.
By selectively detecting navigation-relevant text, the mapping system produces a cleaner text map that is more suitable for practical robot navigation.

Although this is beyond the main focus of this section, TextSLAM may be considered an outdated baseline.
To address this concern, we provide an additional comparison with VGGT-SLAM 2.0 \citep{vggtslam20}, a recent semantic SLAM method, in the Appendix \ref{append:modern_comparison}.

\begin{table}[t]
\centering
\caption{Text mapping results in a large scale indoor shopping mall. We compare the same simplified TextSLAM mapping pipeline using either vanilla OCR or the navigation-relevant text detection model. Performance is evaluated over five trajectories totaling 640 m with 41 text instances. Reprojection error and FPS are reported to measure mapping accuracy and computational efficiency, respectively.}
\label{tab:realworld_textmap}
{
\begin{tabular}{lccc}
\toprule
Method & FPS & \makecell{Reprojection error {[px]} \\ mean (SD)} & \makecell{Location offset\\(@10\,m)} \\
\midrule
TextSLAM \citep{text5} + vanilla PP-OCRv5 \citep{ppocrv5} & 57.39 & 22.261 (27.32) & 37.2 cm \\
\textbf{TextSLAM \citep{text5} + fine-tuned PP-OCRv5} & \textbf{68.64} & \textbf{20.283} (9.94) & \textbf{33.9 cm} \\
\bottomrule
\end{tabular}
}
\end{table}

\section{Limitation}
\label{sec:limitation}

The dataset generated by NavOCR contains text instances that can serve as place identifiers, and therefore provides useful supervision for navigation-relevant text detection.
However, the current automatic pipeline extracts query texts from open map resources, which naturally biases the collected images toward signboards of public places and business sites.
As a result, other important categories of navigation-relevant text, such as floor labels and room numbers, may be underrepresented in the generated dataset.

Despite this bias, we observe that models trained with NavOCR can still detect floor labels and room numbers with high accuracy.
We hypothesize that this generalization is possible because many types of navigation-relevant text share similar visual properties, since they are typically designed to be salient and readable for human wayfinding.

In future work, this limitation may be addressed by incorporating LLMs or other semantic reasoning modules into the dataset generation process, while preserving the overall structure of the current pipeline.
This could extend NavOCR to a broader range of navigation-relevant text categories, including floor labels, room numbers, and directional signs.

\bibliographystyle{plainnat}
\bibliography{references}

\clearpage

\appendix
\renewcommand{\appendixname}{}

{\Huge Appendix}
\vspace{1em}

\section{Hyper-parameters \& Prompt}

\subsection{Model Training Hyper-parameters}
\label{append:training_hyperparameters}
\begin{table}[h]
\centering
\caption{Hyperparameters of PP-YOLOE fine-tuning with NavOCR}
\begin{tabular}{lll}
\toprule
\textbf{Category} & \textbf{Parameter} & \textbf{Value} \\ \midrule
\multirow{5}{*}{Optimizer \& LR} & Optimizer type & SGD (momentum = 0.9) \\
 & Base learning rate & 0.01 \\
 & Warm-up & linear (5 epochs) \\
 & LR Scheduler & cosine decay (max epochs = 360) \\
 & L2 regularization & 0.0005 \\ \midrule
\multirow{2}{*}{Training Setup} & Total Epochs & 100 \\
& Number of images & 15,000 \\
& Dataset split & 70 : 15 : 15 \\
 & Batch Size & 8 \\ \midrule
\multirow{4}{*}{Model Specs} & Backbone & CSPResNet \\
 & Exponential Moving Average Decay & 0.9998 \\
 & Num Classes & 1 \\ \midrule
\multirow{3}{*}{Loss Weights} & Class Loss Weight & 1.0 \\
 & IoU Loss Weight & 2.5 \\
 & DFL Loss Weight & 0.5 \\ \midrule
\multirow{2}{*}{Data Augmentation} & Random resize scale & 320 -- 768 \\
 & Eval/Test Size & 640 $\times$ 640 \\ \bottomrule
\end{tabular}
\end{table}

\subsection{Natural Language Prompt for Grounding DINO}
\label{append:dino_prompt}
\begin{verbatim}
    # Prompt A:
    "signboard. shop sign. frontstore sign. floor label. \\
    signboard text. shop sign text."

    # Prompt B:
    "signboard. shop sign. frontstore sign. floor label. \\
    text in signboard. text in shop sign."
\end{verbatim}

\subsection{Prompt for LLM Generator and Reranker}
\label{append:llm_prompt}
\begin{verbatim}
prompt 1:
    "Pick place names (shops, buildings, rooms) from this OCR text. Ignore 
     ads, prices, promos.\n"
    "Return a JSON array.\n"
    "TEXT: {items}"
    
prompt 2:
    "From OCR text, return only text that identifies a place (shop, building, 
     room, floor).\n"
    "Drop ads, prices, slogans.\n"
    "JSON array only.\n"
    "TEXT: {items}"
    
prompt 3:
    "A robot navigates by signboard names. From this OCR text, return the 
     text naming the place.\n"
    "Nothing else. JSON array.\n"
    "TEXT: {items}"
    
prompt 4:
    "Keep only place-identifying text; drop ads and prices.\n"
    "'Example: ["SALE", "STARBUCKS", "-50%"] -> ["STARBUCKS"]\n'"
    "Input: {items}\n"
    "Output:"
    
prompt 5:
    "You are filtering OCR text extracted from indoor signboards for a 
     navigation system. The text may be in any language. From the input 
     list, keep only strings that identify a place, and return them as 
     a JSON array of strings.\n"
    "KEEP a string if it satisfies any of these conditions:\n"
    "    - It is the proper name of a shop, restaurant, cafe, or brand 
     (e.g. a storefront name on a signboard).\n"
    "    - It names a facility or room: restroom, elevator, exit, 
     information desk, parking, or a numbered room/gate.\n"
    "-     It is a floor or zone designator such as B1, 2F, or a wing/
     section label.\n"
    "DROP a string if any of these conditions apply:\n"
    "    - Advertising or promotion: discounts, percentages, prices, 
     "SALE", "OPEN", "NEW", seasonal event text.\n"
    "    - Slogans, menu items, product names, or descriptive marketing 
     copy.\n"
    "    - Opening hours, phone numbers, URLs, or dates.\n"
    "    - OCR noise: single stray characters or fragments that do not 
     form a name.\n"
    "Edge-case rules:\n"
    "    - If a string mixes a place name with promo text, keep it only 
     when the place name dominates; do not rewrite or trim strings.\n"
    "    - Keep each kept string exactly as it appears in the input, 
     including case and spacing.\n"
    "    - Do not deduplicate, translate, or reorder; preserve input 
     order.\n"
    "    - If nothing qualifies, return [].\n"
    "Return the JSON array only, with no explanation.\n"
    "TEXT: {items}"

prompt 6:
    "Pick place names (shops, buildings, rooms) from this OCR text. Ignore
     ads, prices, promos.\n"
    "OCR may contain a few typos; a misspelled place name still counts. 
     Copy strings exactly as given, do not fix spelling.\n"
    "Return a JSON array.\n"
    "TEXT: {items}"

\end{verbatim}

\newpage
\section{Additional Results Visualization}
\subsection{Navigation-Relevant Text Detection with NavOCR Visualization}
\begin{figure}[h]
    \centering
    \includegraphics[width=1.0\linewidth]{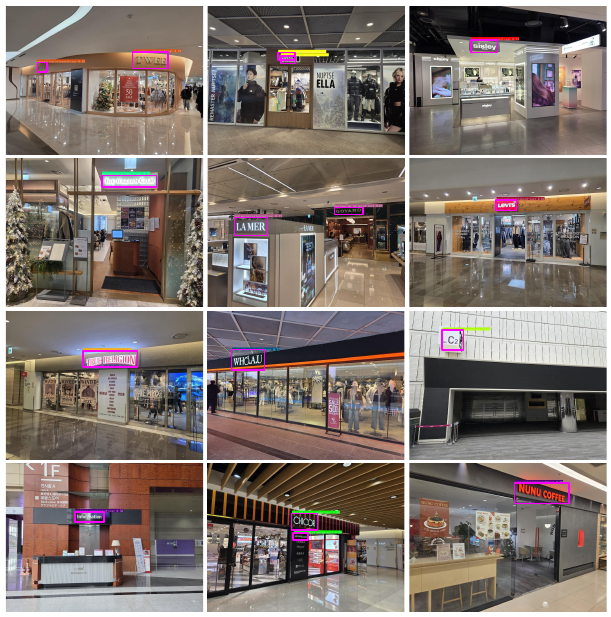}
    \caption{More NavOCR results.}
\end{figure}

\newpage
\subsection{Text Instance Map Visualization}
\begin{figure}[h]
    \vspace{-1em}
    \centering
    \includegraphics[width=0.7\linewidth]{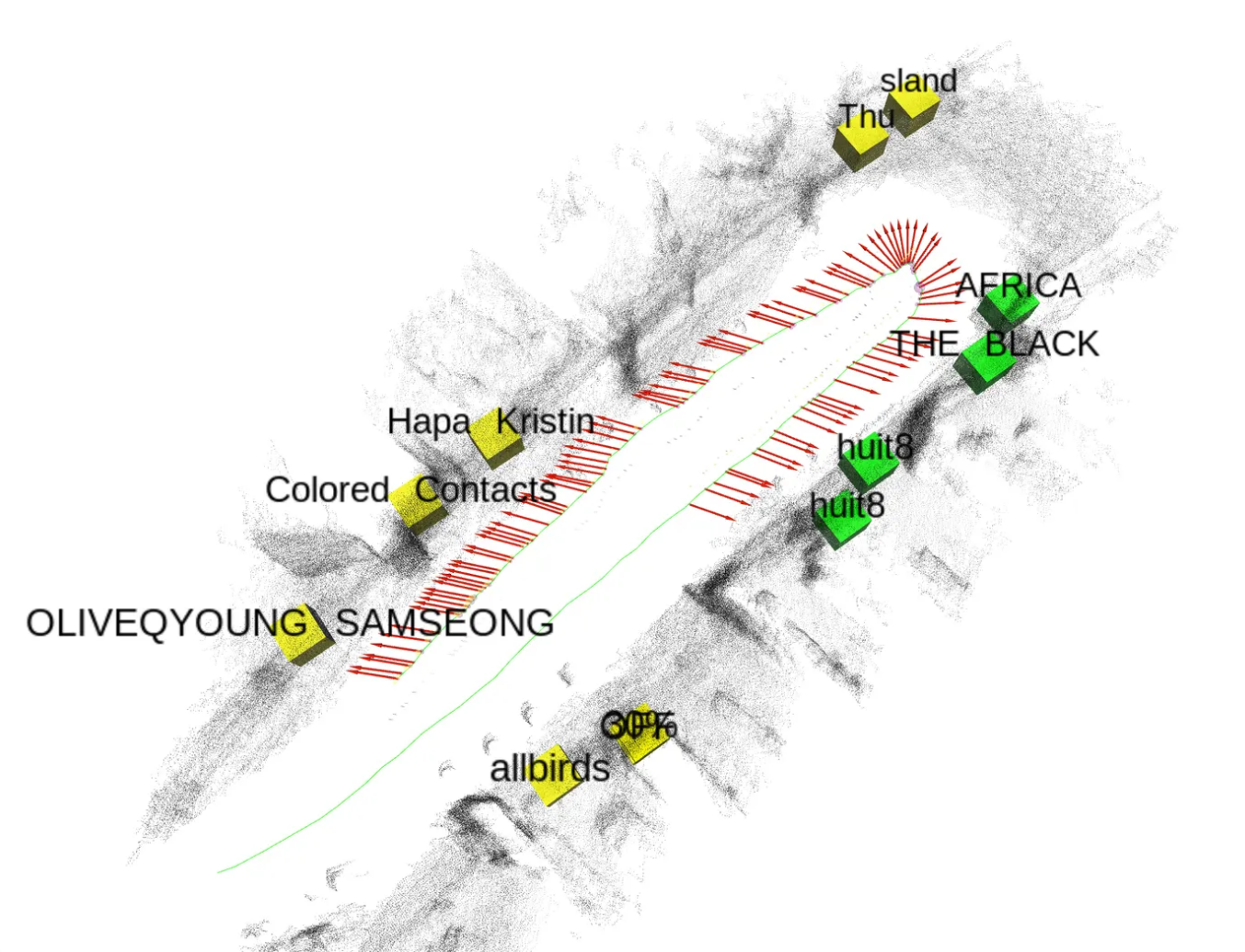}
    \caption{Map of trajectory 1.}
\end{figure}

\begin{figure}[h]
    \vspace{-1em}
    \centering
    \includegraphics[width=\linewidth]{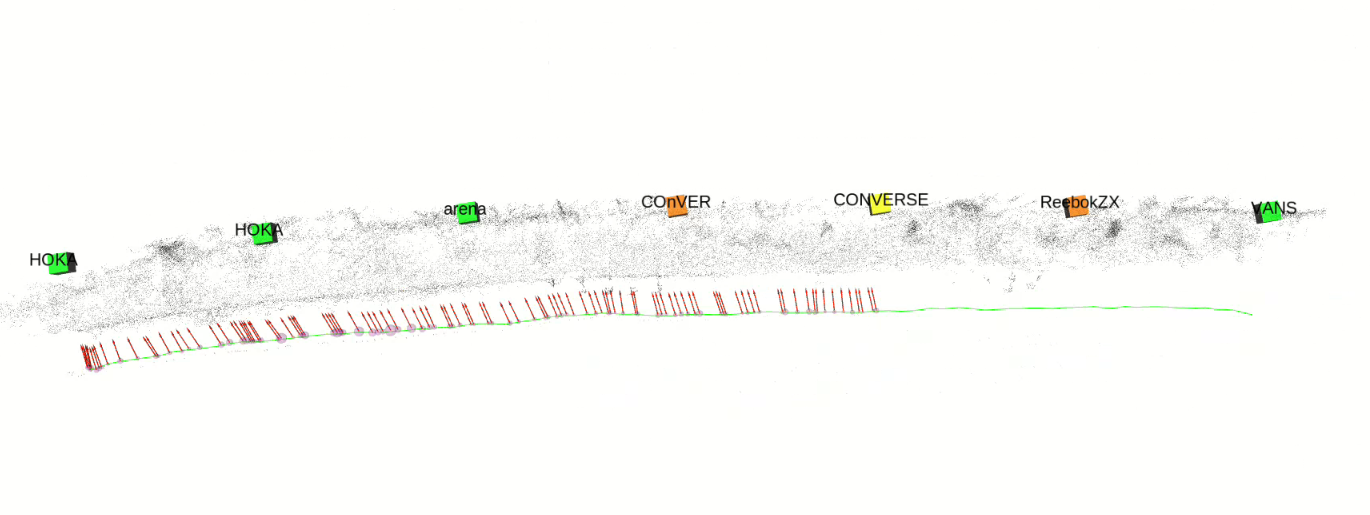}
    \caption{Map of trajectory 2.}
\end{figure}

\begin{figure}[h]
    \vspace{-1em}
    \centering
    \includegraphics[width=\linewidth]{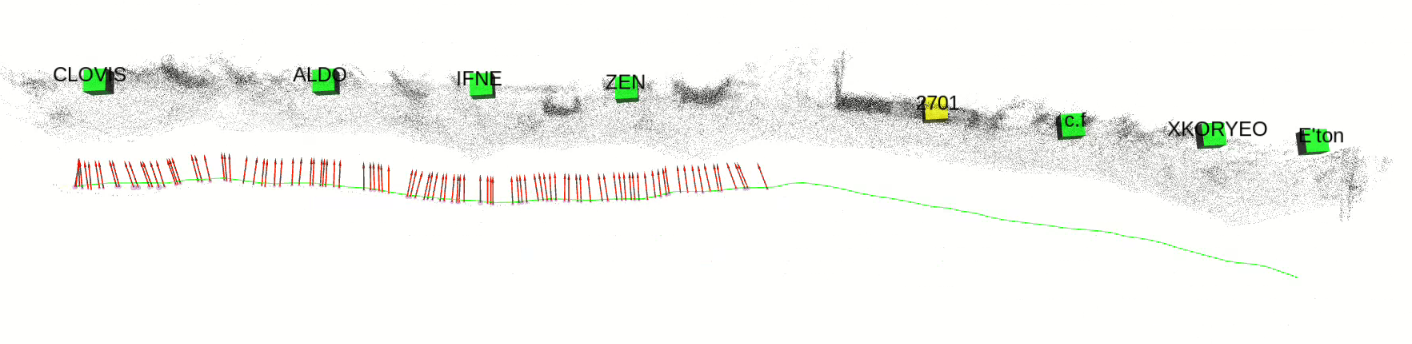}
    \caption{Map of trajectory 3.}
\end{figure}

\begin{figure}[h]
    \vspace{-1em}
    \centering
    \includegraphics[width=\linewidth]{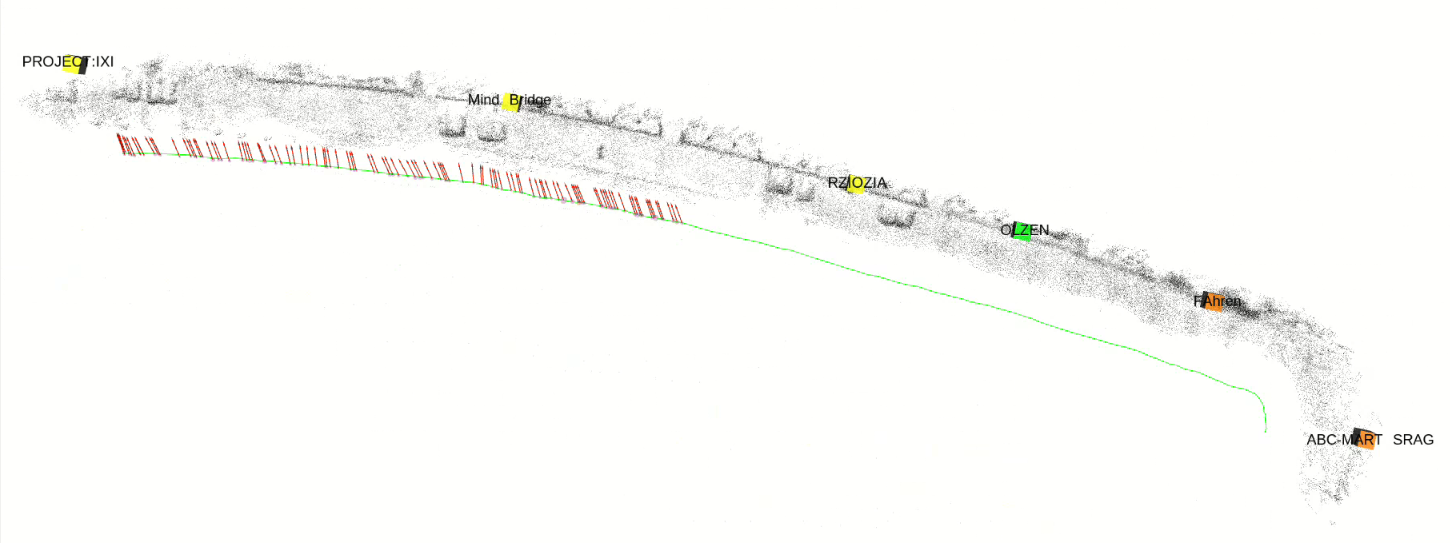}
    \caption{Map of trajectory 4.}
\end{figure}

\begin{figure}[h]
    \vspace{-1em}
    \centering
    \includegraphics[width=\linewidth]{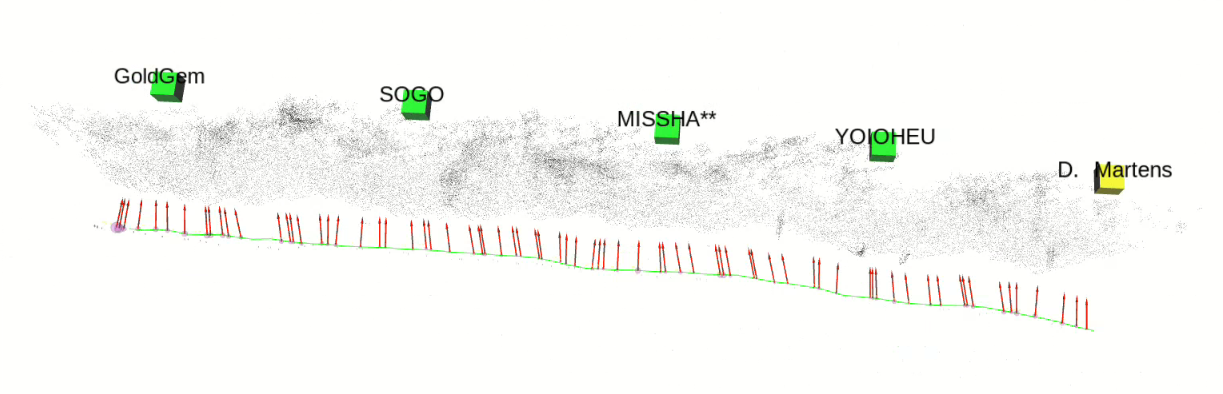}
    \caption{Map of trajectory 5.}
\end{figure}

\newpage
\section{Additional Experimental Results}

\subsection{Dataset Quality Results for All Six Prompts}
\label{append:dataset_quality_prompts}

\begin{table}[h]
\centering
\small
\caption{Agreement between dataset generator outputs and human annotations across prompts. Results for six different prompts are reported for each LLM generator.}
\label{append:tab:dataset_quality_prompts}
\begin{tabular}{lcccc}
\toprule
Method & Prompt & F1-score & Precision & Recall \\
\midrule
NavOCR generator (Ours) & -- & \textbf{0.696} & \textbf{0.574} & 0.886 \\
Unfiltered OCR & -- & 0.191 & 0.107 & \textbf{0.895} \\
\midrule
LLM generator (Qwen3.5-9B)
    & p1 & 0.342 & 0.223 & 0.738 \\
    & p2 & 0.277 & 0.207 & 0.415 \\
    & p3 & \textbf{0.420} & 0.289 & 0.772 \\
    & p4 & 0.307 & 0.186 & 0.874 \\
    & p5 & 0.304 & 0.192 & 0.735 \\
    & p6 & 0.328 & 0.208 & 0.778 \\
\midrule
LLM generator (Qwen3.5-35B-A3B)
    & p1 & 0.373 & 0.269 & 0.612 \\
    & p2 & 0.380 & 0.275 & 0.615 \\
    & p3 & \textbf{0.426} & 0.301 & 0.729 \\
    & p4 & 0.323 & 0.202 & 0.803 \\
    & p5 & 0.304 & 0.186 & 0.828 \\
    & p6 & 0.321 & 0.204 & 0.745 \\
\bottomrule
\end{tabular}
\end{table}

\newpage
\subsection{Inference Speed Results for All Six Prompts}
\label{append:inference_speed_prompt}

\begin{table*}[h]
\centering
\small
\caption{Inference speed of NavOCR-trained models and LLM-based rerankers across six prompts.}
\label{append:tab:inference_speed_prompt}
\begin{tabular}{lcccc}
\toprule
Method & Prompt & AP@0.25 & AP@0.50 & FPS \\
\midrule
PP-YOLOE (NavOCR) & -- & \textbf{0.827} & \textbf{0.711} & 111.1 \\
RT-DETRv2 (NavOCR) & -- & -- & -- & \textbf{142.9} \\
PP-OCRv5 (NavOCR) & -- & 0.463 & 0.344 & 68.0 \\
\midrule
PP-OCRv5 + LLM reranker (Qwen3.5-0.8B)
    & p1 & \textbf{0.199} & \textbf{0.162} & 8.44 \\
    & p2 & 0.054 & 0.041 & 9.61 \\
    & p3 & 0.148 & 0.121 & 9.59 \\
    & p4 & 0.165 & 0.133 & 9.41 \\
    & p5 & 0.077 & 0.060 & 9.00 \\
    & p6 & 0.199 & 0.161 & 8.40 \\
\midrule
PP-OCRv5 + LLM reranker (Qwen3.5-2B)
    & p1 & \textbf{0.224} & \textbf{0.183} & 8.07 \\
    & p2 & 0.075 & 0.058 & 9.75 \\
    & p3 & 0.165 & 0.132 & 8.83 \\
    & p4 & 0.184 & 0.150 & 8.81 \\
    & p5 & 0.097 & 0.076 & 8.46 \\
    & p6 & 0.223 & 0.180 & 7.93 \\
\midrule
PP-OCRv5 + LLM reranker (Qwen3.5-4B)
    & p1 & 0.200 & 0.162 & 5.68 \\
    & p2 & 0.104 & 0.084 & 7.40 \\
    & p3 & 0.212 & 0.172 & 6.44 \\
    & p4 & 0.222 & 0.181 & 5.84 \\
    & p5 & 0.215 & 0.175 & 4.98 \\
    & p6 & \textbf{0.226} & \textbf{0.183} & 5.34 \\
\midrule
PP-OCRv5 + LLM reranker (Qwen3.5-9B)
    & p1 & 0.230 & 0.187 & 4.09 \\
    & p2 & 0.136 & 0.112 & 4.70 \\
    & p3 & \textbf{0.266} & \textbf{0.220} & 5.21 \\
    & p4 & 0.228 & 0.185 & 4.30 \\
    & p5 & 0.205 & 0.168 & 3.72 \\
    & p6 & 0.249 & 0.202 & 3.93 \\
\bottomrule
\end{tabular}
\end{table*}


\subsection{Comparison with Modern SLAM Pipeline on Text Mapping}
\label{append:modern_comparison}
Although this is beyond the main focus of this paper, TextSLAM \citep{text5} may be considered an outdated baseline.
To address this concern, we provide an additional comparison with VGGT-SLAM 2.0 \citep{vggtslam20}, a recent semantic SLAM method.
In Table \ref{tab:slam_comparison}, we report the navigation-relevant text detection performance of VGGT-SLAM 2.0.
Although it outperformed TextSLAM (with PP-YOLOE fine-tuned on NavOCR) with some of the tested prompts, its average performance across all prompts was lower, while it also required greater computational resources.
More importantly, recent pipelines such as VGGT-SLAM 2.0 support only offline retrieval.
This limits their applicability to tasks such as localization, which require online text detection.
In contrast, the model trained on NavOCR is designed for online detection.
We performed the evaluation using a five-minute video sequence.

\begin{table}[h]
\centering
\small
\caption{Comparison of TextSLAM with NavOCR and VGGT-SLAM 2.0 in terms of AP and inference speed.}
\label{tab:slam_comparison}
\begin{tabular}{lccc}
\toprule
Method & AP@0.25 & AP@0.50 & FPS \\
\midrule
TextSLAM w/ PP-YOLOE (NavOCR) & 0.899 & 0.856 & \textbf{68.64} \\
VGGT-SLAM 2.0 (best) & \textbf{0.954} & \textbf{0.933} & 7.30 \\
VGGT-SLAM 2.0 (average) & 0.677 & 0.665 & 7.30 \\
\bottomrule
\end{tabular}
\end{table}

\clearpage

\newpage
\section*{NeurIPS Paper Checklist}

\begin{enumerate}

\item {\bf Claims}
    \item[] Question: Do the main claims made in the abstract and introduction accurately reflect the paper's contributions and scope?
    \item[] Answer: \answerYes{} 
    \item[] Justification: Yes. We have verified that the claims made in the introduction and abstract are reflected in the experimental results. We also mentioned in the benchmark section that our experimental environments include shopping malls, outdoor commercial streets, and a convention center.
    \item[] Guidelines:
    \begin{itemize}
        \item The answer \answerNA{} means that the abstract and introduction do not include the claims made in the paper.
        \item The abstract and/or introduction should clearly state the claims made, including the contributions made in the paper and important assumptions and limitations. A \answerNo{} or \answerNA{} answer to this question will not be perceived well by the reviewers. 
        \item The claims made should match theoretical and experimental results, and reflect how much the results can be expected to generalize to other settings. 
        \item It is fine to include aspirational goals as motivation as long as it is clear that these goals are not attained by the paper. 
    \end{itemize}

\item {\bf Limitations}
    \item[] Question: Does the paper discuss the limitations of the work performed by the authors?
    \item[] Answer: \answerYes{} 
    \item[] Justification: Yes. The corresponding section appears at the end of the main content.
    \item[] Guidelines:
    \begin{itemize}
        \item The answer \answerNA{} means that the paper has no limitation while the answer \answerNo{} means that the paper has limitations, but those are not discussed in the paper. 
        \item The authors are encouraged to create a separate ``Limitations'' section in their paper.
        \item The paper should point out any strong assumptions and how robust the results are to violations of these assumptions (e.g., independence assumptions, noiseless settings, model well-specification, asymptotic approximations only holding locally). The authors should reflect on how these assumptions might be violated in practice and what the implications would be.
        \item The authors should reflect on the scope of the claims made, e.g., if the approach was only tested on a few datasets or with a few runs. In general, empirical results often depend on implicit assumptions, which should be articulated.
        \item The authors should reflect on the factors that influence the performance of the approach. For example, a facial recognition algorithm may perform poorly when image resolution is low or images are taken in low lighting. Or a speech-to-text system might not be used reliably to provide closed captions for online lectures because it fails to handle technical jargon.
        \item The authors should discuss the computational efficiency of the proposed algorithms and how they scale with dataset size.
        \item If applicable, the authors should discuss possible limitations of their approach to address problems of privacy and fairness.
        \item While the authors might fear that complete honesty about limitations might be used by reviewers as grounds for rejection, a worse outcome might be that reviewers discover limitations that aren't acknowledged in the paper. The authors should use their best judgment and recognize that individual actions in favor of transparency play an important role in developing norms that preserve the integrity of the community. Reviewers will be specifically instructed to not penalize honesty concerning limitations.
    \end{itemize}

\item {\bf Theory assumptions and proofs}
    \item[] Question: For each theoretical result, does the paper provide the full set of assumptions and a complete (and correct) proof?
    \item[] Answer: \answerNA{} 
    \item[] Justification: This paper does not present any theoretical results or discussions.
    \item[] Guidelines:
    \begin{itemize}
        \item The answer \answerNA{} means that the paper does not include theoretical results. 
        \item All the theorems, formulas, and proofs in the paper should be numbered and cross-referenced.
        \item All assumptions should be clearly stated or referenced in the statement of any theorems.
        \item The proofs can either appear in the main paper or the supplemental material, but if they appear in the supplemental material, the authors are encouraged to provide a short proof sketch to provide intuition. 
        \item Inversely, any informal proof provided in the core of the paper should be complemented by formal proofs provided in appendix or supplemental material.
        \item Theorems and Lemmas that the proof relies upon should be properly referenced. 
    \end{itemize}

    \item {\bf Experimental result reproducibility}
    \item[] Question: Does the paper fully disclose all the information needed to reproduce the main experimental results of the paper to the extent that it affects the main claims and/or conclusions of the paper (regardless of whether the code and data are provided or not)?
    \item[] Answer: \answerYes{} 
    \item[] Justification: Yes. The benchmark and application sections describe the experimental environments, equipment, dataset types and lengths, metrics, and the procedure used to compute each average value. We have also added the necessary training hyperparameters to the appendix.
    \item[] Guidelines:
    \begin{itemize}
        \item The answer \answerNA{} means that the paper does not include experiments.
        \item If the paper includes experiments, a \answerNo{} answer to this question will not be perceived well by the reviewers: Making the paper reproducible is important, regardless of whether the code and data are provided or not.
        \item If the contribution is a dataset and\slash or model, the authors should describe the steps taken to make their results reproducible or verifiable. 
        \item Depending on the contribution, reproducibility can be accomplished in various ways. For example, if the contribution is a novel architecture, describing the architecture fully might suffice, or if the contribution is a specific model and empirical evaluation, it may be necessary to either make it possible for others to replicate the model with the same dataset, or provide access to the model. In general. releasing code and data is often one good way to accomplish this, but reproducibility can also be provided via detailed instructions for how to replicate the results, access to a hosted model (e.g., in the case of a large language model), releasing of a model checkpoint, or other means that are appropriate to the research performed.
        \item While NeurIPS does not require releasing code, the conference does require all submissions to provide some reasonable avenue for reproducibility, which may depend on the nature of the contribution. For example
        \begin{enumerate}
            \item If the contribution is primarily a new algorithm, the paper should make it clear how to reproduce that algorithm.
            \item If the contribution is primarily a new model architecture, the paper should describe the architecture clearly and fully.
            \item If the contribution is a new model (e.g., a large language model), then there should either be a way to access this model for reproducing the results or a way to reproduce the model (e.g., with an open-source dataset or instructions for how to construct the dataset).
            \item We recognize that reproducibility may be tricky in some cases, in which case authors are welcome to describe the particular way they provide for reproducibility. In the case of closed-source models, it may be that access to the model is limited in some way (e.g., to registered users), but it should be possible for other researchers to have some path to reproducing or verifying the results.
        \end{enumerate}
    \end{itemize}

\item {\bf Open access to data and code}
    \item[] Question: Does the paper provide open access to the data and code, with sufficient instructions to faithfully reproduce the main experimental results, as described in supplemental material?
    \item[] Answer: \answerYes{} 
    \item[] Justification: Yes. We provide the dataset generator and model inference code through an anonymous Git repository. However, the first step, image collection using open map resources and search engines, is currently omitted. This is because the Google Search API we used recently stopped accepting new users. A Selenium-based replacement is possible, but we have not yet reached a clear conclusion regarding its terms of use. We will organize the image collection component and add it in a usable form soon. In addition, we have uploaded a subset of the testsets to avoid exposing nationality-related information. The remaining testsets will also be uploaded later.
    \item[] Guidelines:
    \begin{itemize}
        \item The answer \answerNA{} means that paper does not include experiments requiring code.
        \item Please see the NeurIPS code and data submission guidelines (\url{https://neurips.cc/public/guides/CodeSubmissionPolicy}) for more details.
        \item While we encourage the release of code and data, we understand that this might not be possible, so \answerNo{} is an acceptable answer. Papers cannot be rejected simply for not including code, unless this is central to the contribution (e.g., for a new open-source benchmark).
        \item The instructions should contain the exact command and environment needed to run to reproduce the results. See the NeurIPS code and data submission guidelines (\url{https://neurips.cc/public/guides/CodeSubmissionPolicy}) for more details.
        \item The authors should provide instructions on data access and preparation, including how to access the raw data, preprocessed data, intermediate data, and generated data, etc.
        \item The authors should provide scripts to reproduce all experimental results for the new proposed method and baselines. If only a subset of experiments are reproducible, they should state which ones are omitted from the script and why.
        \item At submission time, to preserve anonymity, the authors should release anonymized versions (if applicable).
        \item Providing as much information as possible in supplemental material (appended to the paper) is recommended, but including URLs to data and code is permitted.
    \end{itemize}

\item {\bf Experimental setting/details}
    \item[] Question: Does the paper specify all the training and test details (e.g., data splits, hyperparameters, how they were chosen, type of optimizer) necessary to understand the results?
    \item[] Answer: \answerYes{} 
    \item[] Justification: Yes. We have added detailed information about this to the appendix.
    \item[] Guidelines:
    \begin{itemize}
        \item The answer \answerNA{} means that the paper does not include experiments.
        \item The experimental setting should be presented in the core of the paper to a level of detail that is necessary to appreciate the results and make sense of them.
        \item The full details can be provided either with the code, in appendix, or as supplemental material.
    \end{itemize}

\item {\bf Experiment statistical significance}
    \item[] Question: Does the paper report error bars suitably and correctly defined or other appropriate information about the statistical significance of the experiments?
    \item[] Answer: \answerYes{} 
    \item[] Justification: Yes. We have included the mean and variance values in the experimental results, and described how the mean values were computed in the Application 2 section.
    \item[] Guidelines:
    \begin{itemize}
        \item The answer \answerNA{} means that the paper does not include experiments.
        \item The authors should answer \answerYes{} if the results are accompanied by error bars, confidence intervals, or statistical significance tests, at least for the experiments that support the main claims of the paper.
        \item The factors of variability that the error bars are capturing should be clearly stated (for example, train/test split, initialization, random drawing of some parameter, or overall run with given experimental conditions).
        \item The method for calculating the error bars should be explained (closed form formula, call to a library function, bootstrap, etc.)
        \item The assumptions made should be given (e.g., Normally distributed errors).
        \item It should be clear whether the error bar is the standard deviation or the standard error of the mean.
        \item It is OK to report 1-sigma error bars, but one should state it. The authors should preferably report a 2-sigma error bar than state that they have a 96\% CI, if the hypothesis of Normality of errors is not verified.
        \item For asymmetric distributions, the authors should be careful not to show in tables or figures symmetric error bars that would yield results that are out of range (e.g., negative error rates).
        \item If error bars are reported in tables or plots, the authors should explain in the text how they were calculated and reference the corresponding figures or tables in the text.
    \end{itemize}

\item {\bf Experiments compute resources}
    \item[] Question: For each experiment, does the paper provide sufficient information on the computer resources (type of compute workers, memory, time of execution) needed to reproduce the experiments?
    \item[] Answer: \answerYes{} 
    \item[] Justification: Yes. We have provided detailed information on this in the benchmark setup section.
    \item[] Guidelines:
    \begin{itemize}
        \item The answer \answerNA{} means that the paper does not include experiments.
        \item The paper should indicate the type of compute workers CPU or GPU, internal cluster, or cloud provider, including relevant memory and storage.
        \item The paper should provide the amount of compute required for each of the individual experimental runs as well as estimate the total compute. 
        \item The paper should disclose whether the full research project required more compute than the experiments reported in the paper (e.g., preliminary or failed experiments that didn't make it into the paper). 
    \end{itemize}
    
\item {\bf Code of ethics}
    \item[] Question: Does the research conducted in the paper conform, in every respect, with the NeurIPS Code of Ethics \url{https://neurips.cc/public/EthicsGuidelines}?
    \item[] Answer: \answerYes{} 
    \item[] Justification: Yes. We have ensured that our work complies with the NeurIPS Code of Ethics.
    \item[] Guidelines:
    \begin{itemize}
        \item The answer \answerNA{} means that the authors have not reviewed the NeurIPS Code of Ethics.
        \item If the authors answer \answerNo, they should explain the special circumstances that require a deviation from the Code of Ethics.
        \item The authors should make sure to preserve anonymity (e.g., if there is a special consideration due to laws or regulations in their jurisdiction).
    \end{itemize}

\item {\bf Broader impacts}
    \item[] Question: Does the paper discuss both potential positive societal impacts and negative societal impacts of the work performed?
    \item[] Answer: \answerNA{} 
    \item[] Justification: We do not believe this study raises additional social impact concerns. The text associated with places is already publicly available through many services, and our work focuses on leveraging this information for navigation-related applications.
    \item[] Guidelines:
    \begin{itemize}
        \item The answer \answerNA{} means that there is no societal impact of the work performed.
        \item If the authors answer \answerNA{} or \answerNo, they should explain why their work has no societal impact or why the paper does not address societal impact.
        \item Examples of negative societal impacts include potential malicious or unintended uses (e.g., disinformation, generating fake profiles, surveillance), fairness considerations (e.g., deployment of technologies that could make decisions that unfairly impact specific groups), privacy considerations, and security considerations.
        \item The conference expects that many papers will be foundational research and not tied to particular applications, let alone deployments. However, if there is a direct path to any negative applications, the authors should point it out. For example, it is legitimate to point out that an improvement in the quality of generative models could be used to generate Deepfakes for disinformation. On the other hand, it is not needed to point out that a generic algorithm for optimizing neural networks could enable people to train models that generate Deepfakes faster.
        \item The authors should consider possible harms that could arise when the technology is being used as intended and functioning correctly, harms that could arise when the technology is being used as intended but gives incorrect results, and harms following from (intentional or unintentional) misuse of the technology.
        \item If there are negative societal impacts, the authors could also discuss possible mitigation strategies (e.g., gated release of models, providing defenses in addition to attacks, mechanisms for monitoring misuse, mechanisms to monitor how a system learns from feedback over time, improving the efficiency and accessibility of ML).
    \end{itemize}
    
\item {\bf Safeguards}
    \item[] Question: Does the paper describe safeguards that have been put in place for responsible release of data or models that have a high risk for misuse (e.g., pre-trained language models, image generators, or scraped datasets)?
    \item[] Answer: \answerNA{} 
    \item[] Justification: Safeguards-related risks are not applicable to this study.
    \item[] Guidelines:
    \begin{itemize}
        \item The answer \answerNA{} means that the paper poses no such risks.
        \item Released models that have a high risk for misuse or dual-use should be released with necessary safeguards to allow for controlled use of the model, for example by requiring that users adhere to usage guidelines or restrictions to access the model or implementing safety filters. 
        \item Datasets that have been scraped from the Internet could pose safety risks. The authors should describe how they avoided releasing unsafe images.
        \item We recognize that providing effective safeguards is challenging, and many papers do not require this, but we encourage authors to take this into account and make a best faith effort.
    \end{itemize}

\item {\bf Licenses for existing assets}
    \item[] Question: Are the creators or original owners of assets (e.g., code, data, models), used in the paper, properly credited and are the license and terms of use explicitly mentioned and properly respected?
    \item[] Answer: \answerYes{} 
    \item[] Justification: We have confirmed that all sources and assets used in our work are licensed under either the MIT License or Apache-2.0. Our code will also be released under the Apache-2.0 License, allowing free use.
    \item[] Guidelines:
    \begin{itemize}
        \item The answer \answerNA{} means that the paper does not use existing assets.
        \item The authors should cite the original paper that produced the code package or dataset.
        \item The authors should state which version of the asset is used and, if possible, include a URL.
        \item The name of the license (e.g., CC-BY 4.0) should be included for each asset.
        \item For scraped data from a particular source (e.g., website), the copyright and terms of service of that source should be provided.
        \item If assets are released, the license, copyright information, and terms of use in the package should be provided. For popular datasets, \url{paperswithcode.com/datasets} has curated licenses for some datasets. Their licensing guide can help determine the license of a dataset.
        \item For existing datasets that are re-packaged, both the original license and the license of the derived asset (if it has changed) should be provided.
        \item If this information is not available online, the authors are encouraged to reach out to the asset's creators.
    \end{itemize}

\item {\bf New assets}
    \item[] Question: Are new assets introduced in the paper well documented and is the documentation provided alongside the assets?
    \item[] Answer: \answerYes{} 
    \item[] Justification: Yes. We provide detailed documentation for running the code, and the model is also easily downloadable.
    \item[] Guidelines:
    \begin{itemize}
        \item The answer \answerNA{} means that the paper does not release new assets.
        \item Researchers should communicate the details of the dataset\slash code\slash model as part of their submissions via structured templates. This includes details about training, license, limitations, etc. 
        \item The paper should discuss whether and how consent was obtained from people whose asset is used.
        \item At submission time, remember to anonymize your assets (if applicable). You can either create an anonymized URL or include an anonymized zip file.
    \end{itemize}

\item {\bf Crowdsourcing and research with human subjects}
    \item[] Question: For crowdsourcing experiments and research with human subjects, does the paper include the full text of instructions given to participants and screenshots, if applicable, as well as details about compensation (if any)? 
    \item[] Answer: \answerNA{} 
    \item[] Justification: This study does not include crowdsourcing experiments or research involving human subjects.
    \item[] Guidelines:
    \begin{itemize}
        \item The answer \answerNA{} means that the paper does not involve crowdsourcing nor research with human subjects.
        \item Including this information in the supplemental material is fine, but if the main contribution of the paper involves human subjects, then as much detail as possible should be included in the main paper. 
        \item According to the NeurIPS Code of Ethics, workers involved in data collection, curation, or other labor should be paid at least the minimum wage in the country of the data collector. 
    \end{itemize}

\item {\bf Institutional review board (IRB) approvals or equivalent for research with human subjects}
    \item[] Question: Does the paper describe potential risks incurred by study participants, whether such risks were disclosed to the subjects, and whether Institutional Review Board (IRB) approvals (or an equivalent approval/review based on the requirements of your country or institution) were obtained?
    \item[] Answer: \answerNA{} 
    \item[] Justification: This study does not include research involving human subjects.
    \item[] Guidelines:
    \begin{itemize}
        \item The answer \answerNA{} means that the paper does not involve crowdsourcing nor research with human subjects.
        \item Depending on the country in which research is conducted, IRB approval (or equivalent) may be required for any human subjects research. If you obtained IRB approval, you should clearly state this in the paper. 
        \item We recognize that the procedures for this may vary significantly between institutions and locations, and we expect authors to adhere to the NeurIPS Code of Ethics and the guidelines for their institution. 
        \item For initial submissions, do not include any information that would break anonymity (if applicable), such as the institution conducting the review.
    \end{itemize}

\item {\bf Declaration of LLM usage}
    \item[] Question: Does the paper describe the usage of LLMs if it is an important, original, or non-standard component of the core methods in this research? Note that if the LLM is used only for writing, editing, or formatting purposes and does \emph{not} impact the core methodology, scientific rigor, or originality of the research, declaration is not required.
    \item[] Answer: \answerNA{} 
    \item[] Justification: This study did not use LLMs as part of the core method.
    \item[] Guidelines:
    \begin{itemize}
        \item The answer \answerNA{} means that the core method development in this research does not involve LLMs as any important, original, or non-standard components.
        \item Please refer to our LLM policy in the NeurIPS handbook for what should or should not be described.
    \end{itemize}

\end{enumerate}

\end{document}